\documentclass[letterpaper]{article} 
\usepackage{aaai2027}  
\usepackage[hyphens]{url}  
\usepackage{graphicx} 
\usepackage{natbib}  
\usepackage{caption} 
\usepackage{algorithm}
\usepackage{algorithmic}

\usepackage{newfloat}
\usepackage{listings}
\DeclareCaptionStyle{ruled}{labelfont=normalfont,labelsep=colon,strut=off} 
\floatstyle{ruled}
\newfloat{listing}{tb}{lst}{}
\floatname{listing}{Listing}

\usepackage{booktabs}
\usepackage{amsmath}
\usepackage{tabularx}
\usepackage{pifont}
\usepackage{multirow}

\usepackage{makecell}
\newcolumntype{C}{>{\centering\arraybackslash}X}
\newcommand{\cmark}{\ding{51}}
\newcommand{\xmark}{\ding{55}}
\title{JODY: Joint Dynamic Actor Graph and Scene Reconstruction}

\author{
Filippo Ghilotti\textsuperscript{\rm 1}\textsuperscript{\rm 2}, Lili Gao\textsuperscript{\rm 1}\textsuperscript{\rm 2}, Julian Ost\textsuperscript{\rm 1}\textsuperscript{\rm 3}, Mario Bijelic\textsuperscript{\rm 1}\textsuperscript{\rm 3}, Felix Heide\textsuperscript{\rm 1}\textsuperscript{\rm 3}
}
\affiliations{
    \textsuperscript{\rm 1}Torc Robotics\\
    \textsuperscript{\rm 2}Zuse Institute Berlin\\
    \textsuperscript{\rm 3}Princeton University\\
    
}

\begin{document}
\nocopyright
\maketitle

\begin{abstract}
Dynamic scene reconstruction requires the reconstruction and tracking of dynamic objects. The first must aggregate observations of each actor over time while tracking determines which observations are fused, where the actor is placed and when it should be visible. This factorization is fragile: fragmented identities, missing actor states, and biased poses split observations of the same actor across multiple assets, blur dynamic objects, and let image reconstruction optimize an incorrect actor graph. Since reconstruction can be used to correct the tracks that determine the scene factorization, the two problems should be solved jointly. We therefore introduce \textbf{Jo}int \textbf{Dy}namic Actor Graph and Scene Reconstruction (\textbf{JODY}), a method that jointly reconstructs dynamic Gaussian scenes and optimizes their actor graphs. JODY treats input $3$D tracks as hypotheses of latent physical actors rather than fixed supervision. It consolidates compatible track fragments into persistent actor roots and uses renders to verify associations, optimize temporally coupled trajectories, and recover missing lifecycle states. Across noisy human tracks, controlled corruptions, and automatically generated pseudo-tracks, JODY improves dynamic PSNR by over $4$\,dB, recovers $42.6\%$ of missing observations, reduces translation and yaw errors by $47.6\%$ and $68.0\%$, and improves identity consistency by $51.3$ IDF1 points. JODY thus enables scalable dynamic reconstruction without assuming reliable actor graphs.
\end{abstract}

\begin{links}
    \link{Project page}{https://light.princeton.edu/jody}
\end{links}
\section{Introduction}
\label{sec:introduction}

\begin{figure}[t]
    \centering
    \includegraphics[width=\columnwidth]{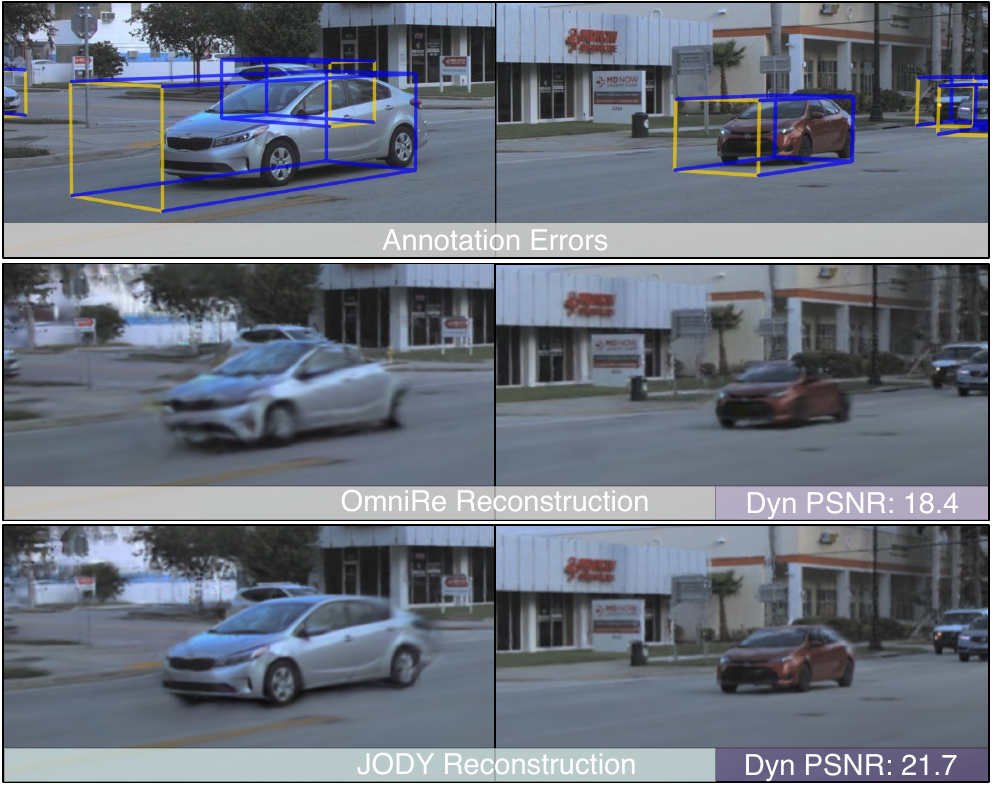}
    \caption{Imperfect annotations can propagate through common object-centric reconstruction methods, such as OmniRe, leading to missing or distorted actors. JODY reconstructs them more faithfully by jointly refining the actor graph and scene representation.}
    \label{fig:teaser}
\end{figure}

Photorealistic reconstruction of driving scenes has become a central tool for building and verifying end-to-end autonomy \cite{hugsim,ljungbergh2024neuroncap,alpasim_2025}: by turning recorded sensor logs into controllable 4D worlds, neural rendering supports closed-loop simulation, sensor-realistic evaluation, and counterfactual testing of models that would otherwise only be validated on the very logs they were trained on. Neural Radiance Fields and Gaussian Splatting~\cite{mildenhall2020nerf,Kerbl20233DGS} have made these reconstructions photorealistic and real-time, and object-centric variants~\cite{ost2021neural,yan2024street,Zhou_2024_CVPR,chen2025omnire} decompose the scene into a static environment and independently controllable actors, so that behaviors can be edited and stress-tested. Yet as physical-AI datasets scale in diversity, sensor complexity, and range~\cite{sun2020scalability,Wang2025AlpamayoR1BR,ghilotti2026truckdrive}, this reconstruction-based verification must run directly on raw logs, at a scale where curated $3$D scene graphs are unavailable and even human annotations are imperfect. As illustrated in Figure \ref{fig:teaser}, bounding boxes can exhibit substantial spatial uncertainty~\cite{9497868}; automated checks reveal missing or misplaced labels~\cite{10484530} and repeated annotations of the same scene can disagree across annotators~\cite{Nowak2025HowMN}.

Meanwhile, vision foundation models, temporal association, and geometric reasoning enable semantic masks, object tracks, and $3$D pseudo-labels to be extracted from raw logs with limited human intervention~\cite{kirillov2023segany,Seidenschwarz2024semoli:,ost2025inrtracker,11533352}. 

The central question therefore is no longer whether every annotation can be made perfect, but whether downstream representations remain reliable when their supervision is uncertain. This issue is especially relevant for object-centric methods~\cite{ost2021neural,yan2024street,Zhou_2024_CVPR,chen2025omnire}, which decompose dynamic driving scenes into a static environment and independently transformable actors. Their controllability depends on a consistent actor graph: each track determines which observations are fused into the same canonical asset, how that asset moves through the scene, and when it should be rendered. This factorization allows individual actors to be edited for simulation, sensor synthesis, and counterfactual evaluation, but makes the scene representation itself dependent on the accuracy of the input tracks. Existing methods address different stages of this process: deformation-based $4$D Gaussian approaches optimize scene motion without persistent semantic actor identities~\cite{Wu_2024_CVPR,yang2023deformable3dgs}; Street Gaussians and OmniRe instantiate canonical actors from supplied tracks~\cite{yan2024street,chen2025omnire}; HUGSim refines their motion under a unicycle-style prior~\cite{Zhou_2024_CVPR,hugsim}; and BezierGS smooths their trajectories through a B\'ezier parameterization~\cite{Ma2025BezierGS}. However, these methods either omit a discrete actor graph or keep it fixed once constructed. Continuous motion refinement therefore cannot consolidate fragmented identities, recover missing lifecycle states, or correct associations between observations and actors. Fragmentation splits observations of the same actor across multiple assets, missed detections leave gaps in its reconstructed trajectory, and inaccurate poses misalign observations in the canonical coordinate frame. Once an erroneous factorization is established, subsequent photometric optimization, dominated by the static background, may further reinforce the underlying error rather than correct it.

While reconstruction methods routinely bring corrupted continuous variables into the optimization loop, from camera calibration to actor pose refinement~\cite{SCNeRF2021,UniCal,lin2021barf,yan2024street,Zhou_2024_CVPR}, they rarely optimize the underlying trajectory structure, including identity and visibility, governing the association of measurements with dynamic actors.

We address this by proposing \textbf{Joint Dynamic Actor Graph and Scene Reconstruction (JODY)}, a dynamic $3$D Gaussian reconstruction method that treats noisy $3D$ tracks as hypotheses about latent physical actors rather than fixed supervision. JODY refines the actor graph by merging compatible track fragments into common actor roots based on video instance IDs, semantic agreement, motion consistency, foreground masks, and depth. During reconstruction, actor-only renders are matched against persistent observations to validate the repaired actors, provide valid trajectories, and recover missing lifecycle states when identity, position, and depth agree. JODY also decouples rendering poses from the input boxes, enabling direct joint optimization of actor position and orientation during the scene reconstruction.
Our contributions are:

\begin{itemize}
\item We introduce a persistent actor-graph construction that consolidates fragmented tracklets into actor roots using multi-view video identities, semantic agreement, motion, and geometric consistency before Gaussian initialization, allowing observations of the same physical actor to share one canonical asset.
\item We develop a joint tracking and reconstruction schema that matches actor-only renders to persistent observations, optimizes temporally coupled actor trajectories and visibility, and recovers verified missing states.
\item We evaluate JODY on noisy human labels, controlled track corruptions, and realistic pseudo-labels across two driving datasets. JODY improves reconstruction by over 4 dB in dynamic PSNR and increases consistency by 51.3 IDF1 points, recovers 42.6\% of missing observations, and reduces translation and orientation errors by 47.6\% and 68.0\% over previous state of the art.
\end{itemize}

\section{Related Work}
\label{sec:related_work}

\begin{figure*}[t]
    \centering
    \includegraphics[width=\textwidth]{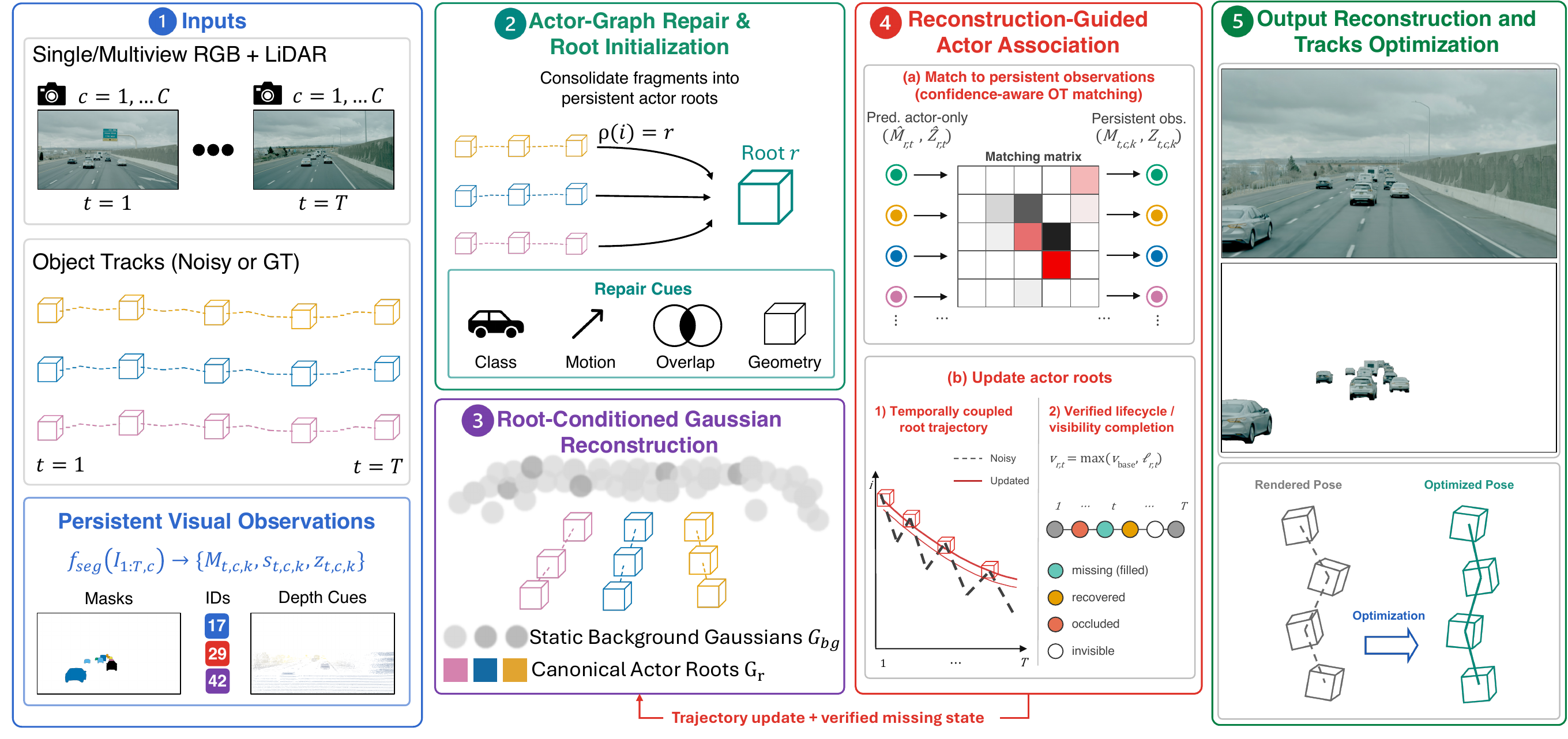}
    \caption{Overview of JODY. Persistent visual observations are used to consolidate fragmented tracklets into actor roots before Gaussian initialization. During reconstruction, actor-only renders are matched to these observations to jointly optimize root trajectories and verify missing lifecycle states. A final trajectory-aware pass optimizes the output boxes.}
    \label{fig:methodfigure}
\end{figure*}

\paragraph{Gaussian Splatting.} Neural radiance fields introduced continuous volumetric representations for novel-view synthesis, but their computational cost motivated more explicit alternatives. 3D Gaussian Splatting (3DGS)~\cite{Kerbl20233DGS} represents scenes with anisotropic Gaussian primitives optimized through differentiable rasterization, enabling high-quality real-time rendering. Subsequent works improve scale robustness~\cite{Yu2024GOF}, organize Gaussians into structured view-adaptive representations~\cite{scaffoldgs}, or adopt surface-aligned primitives for improved geometry~\cite{Huang2DGS2024}. Complementary directions study radiance-field priors, compression, compact representations, and sparse-view reconstruction~\cite{fan2023lightgaussian,Lee_2024_C3DGS,Lee_2024_CVPR,Cheng_2025_ICCV}. These methods improve static-scene representation, whereas we study the robustness of object-centric reconstruction to dynamic actor errors.

\paragraph{Dynamic and Motion-Aware Gaussian Splatting.} Dynamic Gaussian methods model temporal variation either by optimizing persistent primitive trajectories~\cite{luiten2023dynamic}, learning canonical-to-frame deformation fields~\cite{Wu_2024_CVPR,yang2023deformable3dgs}, or parameterizing motion through particle flows and sparse control points~\cite{lin2024gaussian,huang2023sc}. While effective for dynamic view synthesis, these formulations generally operate at the primitive or deformation-field level rather than reasoning about persistent semantic actor identities.

Driving-scene methods often instead factorize the scene into a static background and canonical moving actors. Some infer this decomposition and motion from images, segmentations, or $2$D tracks, reducing explicit $3$D-track supervision~\cite{peng2024desiregs4dstreetgaussians,xu2025adgs,zhang2025iccv-street}. Track-based approaches include DrivingGaussian~\cite{zhou2024drivinggaussian}, Street Gaussians~\cite{yan2024street}, HUGSim~\cite{Zhou_2024_CVPR,hugsim}, BezierGS~\cite{Ma2025BezierGS}, and OmniRe~\cite{chen2025omnire}, which respectively construct actor graphs, canonical foreground assets, motion-prior trajectories, Bézier trajectories, and general urban actor representations. However, these methods either avoid explicit $3$D tracks or treat their associations as fixed; continuous motion refinement cannot repair fragmented identities, identity switches, or missing lifecycle states.

\paragraph{Pseudo-Labeling.} Motion and temporal geometry support $3$D pseudo-label generation and refinement. OYSTER~\cite{zhang_cvpr2023_oyster} filters proposals temporally, SeMoLi~\cite{Seidenschwarz2024semoli:} groups scene-flow trajectories, LISO~\cite{Baur2024ECCV} refines tracked boxes through self-supervised flow, and UniLiPs~\cite{11533352} combines motion, accumulated LiDAR geometry, and image semantics for trajectory-level refinement. Meanwhile, human annotations are also imperfect: spatial label uncertainty has been modeled for public datasets~\cite{9497868}, while ~\cite{10484530} detect real benchmark errors and ~\cite{Nowak2025HowMN} show disagreement between individual annotators and human consensus. Together, these works motivate treating pseudo-labels and nominal ground truth as uncertain observations.

\section{Method}
\label{sec:method}

We formulate JODY as a reconstruction-guided method for jointly reconstructing dynamic scenes and optimizing imperfect labels. The actor graph assigns raw tracklets to persistent physical actors and specifies each actor’s trajectory and visibility over time. As shown in Fig.~\ref{fig:methodfigure}, it consolidates object track fragments into persistent actor roots, reconstructs one canonical Gaussian per root, and optimizes their labels.

\subsection{Persistent Actor-Graph Construction}
\label{sec:actor_graph}

\paragraph{Persistent Visual Cues.} For frame $t$ and camera $c$, the inputs are an RGB image $I_{t,c}$, calibration $\Pi_{t,c}$, optional depth $D_{t,c}$, and a set of object tracklets $\widetilde{\mathcal{T}}$. Each tracklet provides a semantic class, box dimensions, observed poses, and a visibility timeline, but may contain identity fragmentation, missing states, and pose bias. Let $\mathcal{Q}$ denote
the set of class-conditioned segmentation prompts. Independently of the tracklets, a video-segmentation function extracts $K_{t,c}$ persistent camera-local observations:
\begin{equation}
\mathcal{M}_{t,c}
=
f_{\mathrm{seg}}(I_{1:T,c};\mathcal{Q})
=
\left\{
M_{t,c,k},s_{t,c,k},z_{t,c,k}
\right\}_{k=1}^{K_{t,c}},
\label{eq:visual_observations}
\end{equation}
where $M_{t,c,k}$ is a foreground mask, $s_{t,c,k}$ its confidence, $z_{t,c,k}$ its persistent video identity. Projected tracklet cuboids are associated with compatible masks using semantic agreement, containment, overlap, center distance and confidence.

\paragraph{Tracklet Consolidation.} We construct candidate links only between temporally adjacent, class-compatible and non-overlapping tracklets. 
For a candidate $(i,j)$, the metric $e^{\mathrm{mot}}_{ij}$ measures the error of extrapolating tracklet $i$ to the beginning of $j$, their size discrepancy is measured by $e^{\mathrm{size}}_{ij}$, and $f_{\mathrm{id}}(i,j)$ measures agreement of their video identities. We define
\begin{equation}
\begin{aligned}
s^{\mathrm{link}}_{ij}
&=
f_{\mathrm{id}}(i,j)
\exp\left(
-\frac{(e^{\mathrm{mot}}_{ij})^{2}}
{2\sigma_{\mathrm{mot}}^{2}}
\right)
\exp\left(
-\frac{e^{\mathrm{size}}_{ij}}
{\sigma_{\mathrm{size}}}
\right),
\\
\rho
&=
f_{\mathrm{cc}}
\left(
f_{\mathrm{1:1}}
\left(
\{(i,j):s^{\mathrm{link}}_{ij}>\tau_{\mathrm{link}}\}
\right)
\right).
\end{aligned}
\label{eq:tracklet_linking}
\end{equation}
with $\tau_{\mathrm{link}}$ being  the minimum score required to retain a candidate link. The map $\rho(i)=r$ assigns each raw tracklet to a persistent \emph{actor root}. All fragments of a root share one base trajectory $\mathbf{T}^{0}_{r,1:T}$ and one canonical 3D Gaussian asset $\mathcal{G}_{r}$. Each root also stores a small camera-conditioned alias set for video-identity fragments, learned from trusted states.

\paragraph{Root Initialization.} Graph repair is performed before Gaussian initialization, allowing LiDAR observations from every linked fragment to contribute to the same canonical actor. When box-filtered LiDAR support is sparse, we augment it using depth samples inside associated foreground masks, backprojected into the root coordinate frame. Floor-like and spatially implausible points are rejected before voxelization. This stage produces the repaired actor graph, its base trajectories, and the canonical actor assets shown in Fig.~\ref{fig:methodfigure}.

\subsection{Root-Conditioned Gaussian Reconstruction}
\label{sec:gaussian_reconstruction}

The scene is represented by static background Gaussians $\mathcal{G}_{\mathrm{bg}}$ and canonical actor assets $\{\mathcal{G}_{r}\}_{r=1}^{R}$. At time $t$, each actor is transformed by its root pose $\mathbf{T}_{r,t}$ and visibility $v_{r,t}$:
\begin{equation}
\begin{aligned}
\mathcal{G}_{t}
&=
\mathcal{G}_{\mathrm{bg}}
\cup
\bigcup_{r=1}^{R}
f_{\mathrm{pose}}
\left(
\mathcal{G}_{r},
\mathbf{T}_{r,t},
v_{r,t}
\right),
\\
\left(
\widehat{I}_{t,c},
\widehat{A}_{t,c},
\widehat{D}_{t,c}
\right)
&=
f_{\mathrm{render}}
\left(
\mathcal{G}_{t},
\Pi_{t,c}
\right).
\end{aligned}
\label{eq:root_rendering}
\end{equation}
The rendering function includes Gaussian splatting, residual sky composition, and camera-dependent color correction. We retain the standard reconstruction objective:
\begin{equation}
\begin{aligned}
\mathcal{L}_{\mathrm{rec}}
={}&
\lambda_{\mathrm{rgb}}
\left\|
I_{t,c}-\widehat{I}_{t,c}
\right\|_{1}
+
\lambda_{\mathrm{ssim}}
\left[
1-\operatorname{SSIM}
\left(
I_{t,c},\widehat{I}_{t,c}
\right)
\right]
\\
&+
\lambda_{\mathrm{depth}}
\mathcal{L}_{\mathrm{depth}}
+
\mathcal{L}_{\mathrm{reg}},
\end{aligned}
\label{eq:reconstruction_loss}
\end{equation}
where $\mathcal{L}_{\mathrm{reg}}$ collects the sky, color-correction, Gaussian-shape, scale and opacity regularizers. JODY does not only render: it jointly optimizes the actor graph through which dynamic observations are accumulated.

\begin{table*}[t]
    \centering
    \setlength{\tabcolsep}{4pt}
\renewcommand{\arraystretch}{0.95}

\begin{tabularx}{\linewidth}{
    >{\centering\arraybackslash}m{1.8em}
    l*{8}{C}
}
    \toprule
    &
    \multirow{2}{*}{\textbf{Method}}
    & \multicolumn{4}{c}{\textbf{TruckDrive}}
    & \multicolumn{4}{c}{\textbf{nuScenes}} \\
    \cmidrule(lr){3-6}
    \cmidrule(lr){7-10}
    &
    & \textbf{PSNR}
    & \textbf{SSIM}
    & \textbf{Dyn. PSNR}
    & \textbf{Dyn. SSIM}
    & \textbf{PSNR}
    & \textbf{SSIM}
    & \textbf{Dyn. PSNR}
    & \textbf{Dyn. SSIM} \\
    \midrule

    \rotatebox[origin=c]{90}{
    \small\bfseries
    \shortstack{No\\boxes}
}
    & 4D-GS
    & 28.08 & 0.90 & 17.41 & 0.47
    & 24.00 & 0.70 & 21.89 & 0.57 \\

    \midrule

    \multirow{4}{*}{
        \rotatebox[origin=c]{90}{
            \small\bfseries
            \shortstack{GT\\boxes}
        }
    }
    & OmniRe
    & \underline{33.84}
    & \underline{0.95}
    & \underline{25.08}
    & \underline{0.86}
    & 26.18 & 0.81 & \underline{24.99} & \underline{0.77} \\

    & HUGSim
    & 24.76 & 0.95 & 17.89 & 0.76
    & 25.12 & 0.78 & 21.19 & 0.73 \\

    & BezierGS
    & 30.97 & 0.93 & 23.71 & 0.81
    & \underline{27.41} & \underline{0.86} & 23.76 & 0.71 \\

    & \textbf{JODY (ours)}
    & \textbf{35.29}
    & \textbf{0.96}
    & \textbf{29.35}
    & \textbf{0.92}
    & \textbf{28.25}
    & \textbf{0.86}
    & \textbf{26.74}
    & \textbf{0.84} \\

    \midrule

    \multirow[c]{4}{1.4em}[0.55ex]{%
        \centering
        \rotatebox[origin=c]{90}{%
            \small\bfseries
            \shortstack[c]{Corrupted\\boxes}%
        }%
    }
    & OmniRe
    & \underline{31.71}
    & \underline{0.95}
    & 20.74
    & 0.73
    & 24.11 & 0.80 & 20.41 & \underline{0.77} \\

    & HUGSim
    & 24.20 & 0.94 & 15.99 & 0.71
    & 24.01 & 0.74 & 20.13 & 0.71 \\

    & BezierGS
    & 30.78 & 0.93
    & \underline{23.11}
    & \underline{0.80}
    & \underline{27.50} & \underline{0.86} & \underline{22.53} & 0.69 \\

    & \textbf{JODY (ours)}
    & \textbf{34.59}
    & \textbf{0.96}
    & \textbf{27.30}
    & \textbf{0.89}
    & \textbf{28.18}
    & \textbf{0.86}
    & \textbf{25.82}
    & \textbf{0.82} \\

    \midrule

    \multirow{4}{*}{
        \rotatebox[origin=c]{90}{
            \small\bfseries
            \shortstack{Pseudo\\boxes}
        }
    }
    & OmniRe
    & \underline{31.75}
    & \underline{0.95}
    & \underline{20.86}
    & \underline{0.74}
    & 23.43 & 0.79 & \underline{21.81} & \underline{0.78} \\

    & HUGSim
    & 23.87 & 0.94 & 15.75 & 0.71
    & 23.68 & 0.72 & 19.17 & 0.70 \\

    & BezierGS
    & 29.60 & 0.92 & 20.53 & 0.70
    & \underline{27.25} & \underline{0.87} & 21.56 & 0.65 \\

    & \textbf{JODY (ours)}
    & \textbf{33.78}
    & \textbf{0.95}
    & \textbf{23.96}
    & \textbf{0.82}
    & \textbf{27.65}
    & \textbf{0.89}
    & \textbf{25.74}
    & \textbf{0.83} \\

    \bottomrule
\end{tabularx}
    \caption{Image Reconstruction Results under different bounding-box supervision settings.
    Higher is better for all metrics. Best and second-best results within each dataset and box setting are shown in bold and
    underlined, respectively.}
    \label{tab:reconstruction_results}
\end{table*}

\subsection{Reconstruction-Guided Actor Association}
\label{sec:root_correction}

The associated graph provides an initial set of actor-root hypotheses, but tracking and reconstruction are coupled: the trajectory and visibility assigned to each root determine which observations enter its canonical Gaussian asset, while the reconstructed asset provides appearance, silhouette, and depth measurements for correcting the root over time. JODY therefore performs reconstruction-guided actor tracking over the sequence. At selected iterations, each actor-root is rendered independently and matched to persistent visual observations. Trusted matches update the root's identity memory, supervise temporally coupled trajectory residuals, and verify missing  states. This differs from online multi-object tracking: JODY does not produce tracks from detections alone, but optimizes the latent actor graph that controls the reconstruction.

\paragraph{Trusted Actor-Observation Matching.}
At selected training iterations, each candidate root is rendered independently, before applying its current visibility, producing an actor silhouette $\widehat{M}_{r,t,c}$ and depth $\widehat{Z}_{r,t,c}$. A hidden actor can therefore still be localized and optimized.

For readability, we suppress the frame and camera indices below. Let $C^{\mathrm{geo}}_{r,k}$ denote the weighted geometric discrepancy between rendered actor $r$ and visual observation $k$, combining centroid, area, shape, axial orientation, silhouette overlap, and depth. Including mask confidence forms the pairwise cost $C_{r,k}$, and stacking these values forms the cost matrix $\mathbf C$.

We append a dustbin row and column to $\mathbf C$, obtaining $\widetilde{\mathbf C}$, so that actors and observations may remain unmatched. Let $\mathbf P^\star$ denote the resulting entropy-regularized optimal-transport plan under actor and observation marginals $\boldsymbol\mu$ and $\boldsymbol\nu$. Its real actor-to-observation block is then filtered by a binary gate $\boldsymbol\chi$, producing the trusted transport plan $\overline{\mathbf P}$:
\begin{equation}
\begin{aligned}
C_{r,k}
&=
C^{\mathrm{geo}}_{r,k}
+
\lambda_{\mathrm{conf}}
(1-s_{t,c,k}),
\\
\mathbf{P}^{\star}
&=
\mathop{\mathrm{arg\,min}}_{\mathbf{P}
\in\mathcal{U}(\boldsymbol{\mu},\boldsymbol{\nu})}
\left\langle
\mathbf{P},
\widetilde{\mathbf{C}}
\right\rangle
-
\epsilon H(\mathbf{P}),
\overline{\mathbf{P}}
=
\mathbf{P}^{\star}_{1:R,1:K}
\odot
\boldsymbol{\chi}.
\end{aligned}
\label{eq:actor_matching}
\end{equation}
Here, $H(\mathbf P)$ is the transport entropy and $\epsilon$ controls its regularization. The gate $\boldsymbol\chi$ removes assignments with insufficient matched mass, excessive unmatched mass, low mask confidence, ambiguous ownership, invalid lifecycle support, or disagreement with the persistent video identity of the root. Thus, $\mathbf P^\star$ represents all soft correspondences, including unmatched mass, whereas $\overline{\mathbf P}$ contains only correspondences allowed to supervise the actor graph.

Observed states may use a trusted correspondence to initialize the root's camera-local video-identity memory. Missing states are more restrictive and must match an identity already stored by the root or one of its trusted aliases. From $\overline{\mathbf P}$, JODY retains at most one target observation per root.

\paragraph{Temporally Coupled Trajectory.}
Let $\mathbf u_r$ and $\boldsymbol\eta_r$ denote the translation and yaw knots of root $r$. The interpolation function $f_{\mathrm{i}}$ converts these knots into frame-level residuals, while $b_{\mathrm p}$ and $b_\psi$ bound their translation and yaw magnitudes. A binary gate $g_{r,t}$ restricts the correction to eligible states:
\begin{flalign}
&\begin{alignedat}{2}
\Delta\mathbf{p}_{r,t}
&=
g_{r,t}\,
b_{\mathrm p}
\bigl(f_{\mathrm i}(\mathbf u_r,t)\bigr),
\Delta\psi_{r,t}
=
g_{r,t}\,
b_{\psi}
\bigl(f_{\mathrm i}(\boldsymbol\eta_r,t)\bigr),
\\
\mathbf{p}^{\star}_{r,t}
&=
\mathbf{p}^{0}_{r,t}
+
\Delta\mathbf{p}_{r,t},
\mathbf{R}^{\star}_{r,t}
=
\mathbf{R}_{z}(\Delta\psi_{r,t})
\mathbf{R}^{0}_{r,t}.
\end{alignedat}
&&
\raisetag{0.95\baselineskip}
\label{eq:root_trajectory}
\end{flalign}
Trusted geometric matches supervise the residuals, while temporal knots couple neighboring poses and prevent independent frame-wise corrections.

\paragraph{Verified Lifecycle Completion.}
A missing annotation is not immediately exposed to RGB reconstruction. JODY first verifies that the hidden actor agrees with its persistent identity, target-mask location, and depth over repeated observations and cameras. Let $n^{\mathrm{vote}}_{r,t}$ be the number of accepted proposals, $n^{\mathrm{cam}}_{r,t}$ the number of supporting cameras, and $\overline q_{r,t}$ their quality. The binary variable $\ell_{r,t}$ indicates whether the missing state has passed all verification thresholds:
\begin{equation}
\begin{aligned}
\ell_{r,t}
&=
\mathbf{1}
\left[
n^{\mathrm{vote}}_{r,t}\geq\tau_{\mathrm{vote}}
\land
n^{\mathrm{cam}}_{r,t}\geq\tau_{\mathrm{cam}}
\land
\overline{q}_{r,t}\geq\tau_q
\right],
\\
v_{r,t}
&=
\max
\left(
v^{\mathrm{base}}_{r,t},
\ell_{r,t}
\right).
\end{aligned}
\label{eq:verified_lifecycle}
\end{equation}
Once activated, the recovered state uses the same canonical asset $\mathcal G_r$ and receives the standard reconstruction loss.

\paragraph{Training Objective.}
Let $Q_{r,k}^{t,c}$ denote the one-target-per-root assignment extracted from the trusted transport, and let $C_{r,k}^{\mathrm{geo},t,c}$ be its geometric matching cost. Their weighted average defines the root-alignment loss.

For missing boxes, let $a_{r,t}$ be the visibility logit and $\pi_{r,t}=\sigma(a_{r,t})$ its probability before the hard lifecycle overlay. The set $\mathcal S_{\mathrm{gap}}$ contains annotation-missing, lifecycle-eligible states with trusted visual support. For each such state, $y_{r,t}$ is the soft visibility target derived from assignment mass and $w_{r,t}$ is its confidence weight. Finally, $\Delta^2$ denotes the second-order difference between adjacent trajectory knots. We define
\begin{equation}
\begin{aligned}
\mathcal{L}_{\mathrm{root}}
&=
\frac{
\sum_{t,c,r,k}
Q_{r,k}^{t,c}
C_{r,k}^{\mathrm{geo},t,c}
}{
\sum_{t,c,r,k}
Q_{r,k}^{t,c}
+
\varepsilon
},
\\
\mathcal{L}_{\mathrm{gap}}
&=
\frac{
\sum_{(r,t)\in\mathcal{S}_{\mathrm{gap}}}
w_{r,t}\,
\operatorname{BCE}(\pi_{r,t},y_{r,t})
}{
\sum_{(r,t)\in\mathcal{S}_{\mathrm{gap}}}
w_{r,t}
+
\varepsilon
},
\\
\mathcal{L}_{\mathrm{traj}}
&=
\sum_r
\Big[
\lambda_{\mathrm p}\|\mathbf u_r\|_1
+
\lambda_{\psi}\|\boldsymbol\eta_r\|_1
\\[-0.2em]
&\hspace{2.8em}
+
\lambda_{\mathrm{a,p}}\|\Delta^2\mathbf u_r\|_1
+
\lambda_{\mathrm{a,\psi}}\|\Delta^2\boldsymbol\eta_r\|_1
\Big].
\end{aligned}
\label{eq:tacc_losses}
\end{equation}
The auxiliary losses supervise trusted root geometry, missing-state visibility,
and temporal trajectory regularity, while updating only the selected root
trajectory and visibility variables. The complete objective is
\begin{equation}
\mathcal{L}
=
\mathcal{L}_{\mathrm{rec}}
+
\lambda_{\mathrm{root}}
\mathcal{L}_{\mathrm{root}}
+
\lambda_{\mathrm{gap}}
\mathcal{L}_{\mathrm{gap}}
+
\mathcal{L}_{\mathrm{traj}}.
\label{eq:total_objective}
\end{equation}
%

\subsection{Trajectory-Guided Label Optimization}
\label{sec:semantic_export}

The pose that best supports image formation does not necessarily define the most accurate cuboid. JODY therefore exploits the rendered trajectory to optimize the exported semantic boxes in a separate post-optimization branch. Let $\mathcal{E}_{r}$ denote the multi-frame masks, depth observations, camera calibrations, box dimensions, and repaired trajectory associated with root $r$. We estimate a semantic yaw correction and a root-local center correction as
\begin{equation}
\begin{aligned}
\Delta\phi_r
&=
f_{\mathrm{yaw}}
\left(
\mathbf{T}^{\star}_{r,1:T}
\right),
\\
\Delta\mathbf{c}_r
&=
f_{\mathrm{ctr}}
\left(
\mathcal{E}_r
\right).
\end{aligned}
\label{eq:semantic_offsets}
\end{equation}
The semantic pose is obtained by right-composing the corresponding root-local transformation:
\begin{equation}
\mathbf{T}^{\mathrm{sem}}_{r,t}
=
\mathbf{T}^{\star}_{r,t}
\begin{bmatrix}
\mathbf{R}_{z}(\Delta\phi_r)
&
\Delta\mathbf{c}_r
\\
\mathbf{0}^{\top}
&
1
\end{bmatrix}.
\label{eq:semantic_export}
\end{equation}
Corrections are accepted only when are consistent across cameras and temporal subsets.

\begin{figure*}[t]
    \centering
    \includegraphics[width=\textwidth]{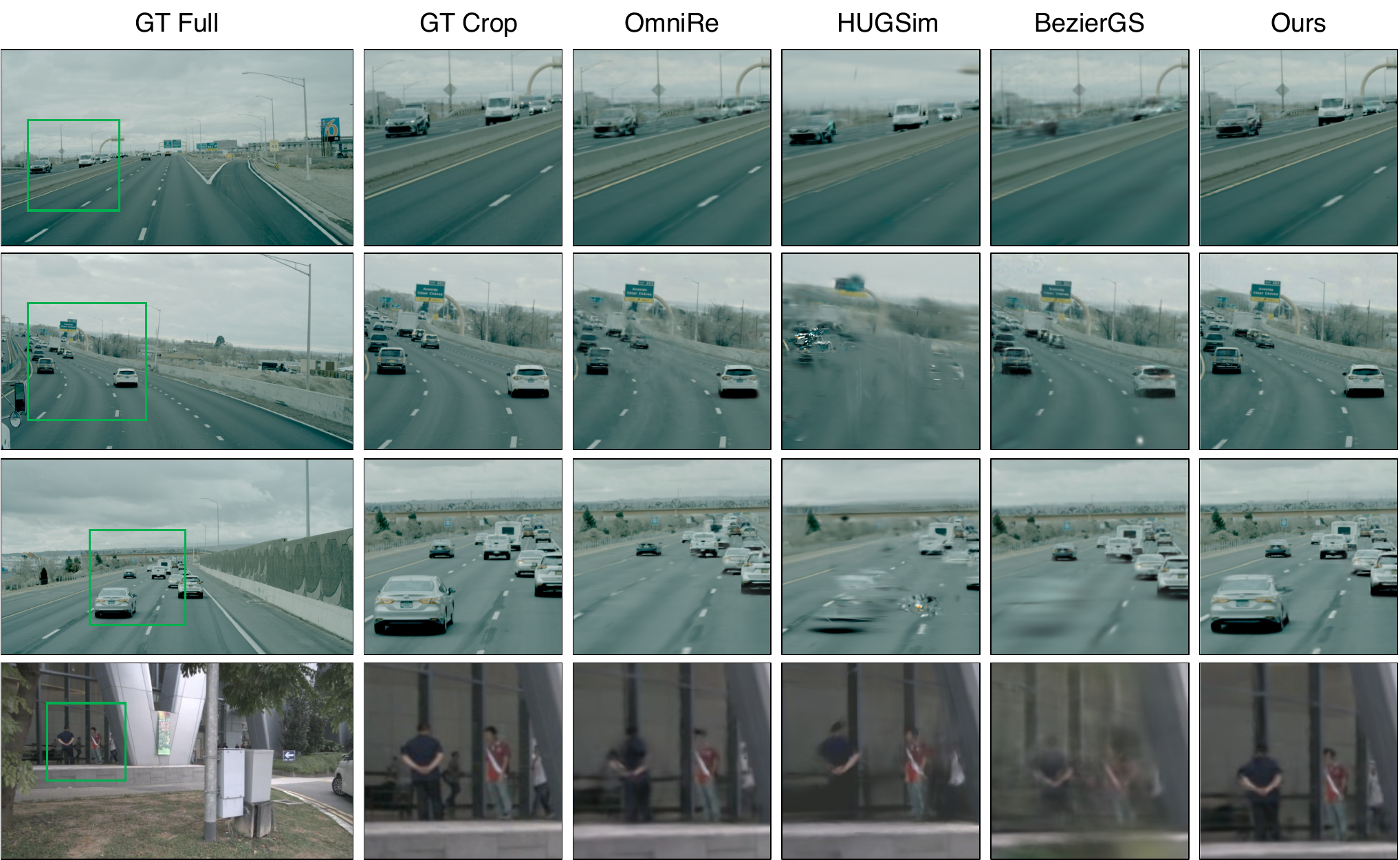}
    \caption{Qualitative reconstruction comparison under imperfect tracks.
    The top three rows show high-speed TruckDrive highway scenes, where small trajectory errors produce large spatial displacements in dynamic actors. The bottom row shows a nuScenes pedestrian scene, where sparse and incomplete observations make actor reconstruction difficult. Compared with OmniRe, HUGSim, and BezierGS, JODY better preserves actor extent and placement, producing sharper dynamic regions and more coherent object geometry across both settings.
    }
    \label{fig:method_results}
\end{figure*}

\begin{figure*}
    \centering
    \includegraphics[width=1\linewidth]{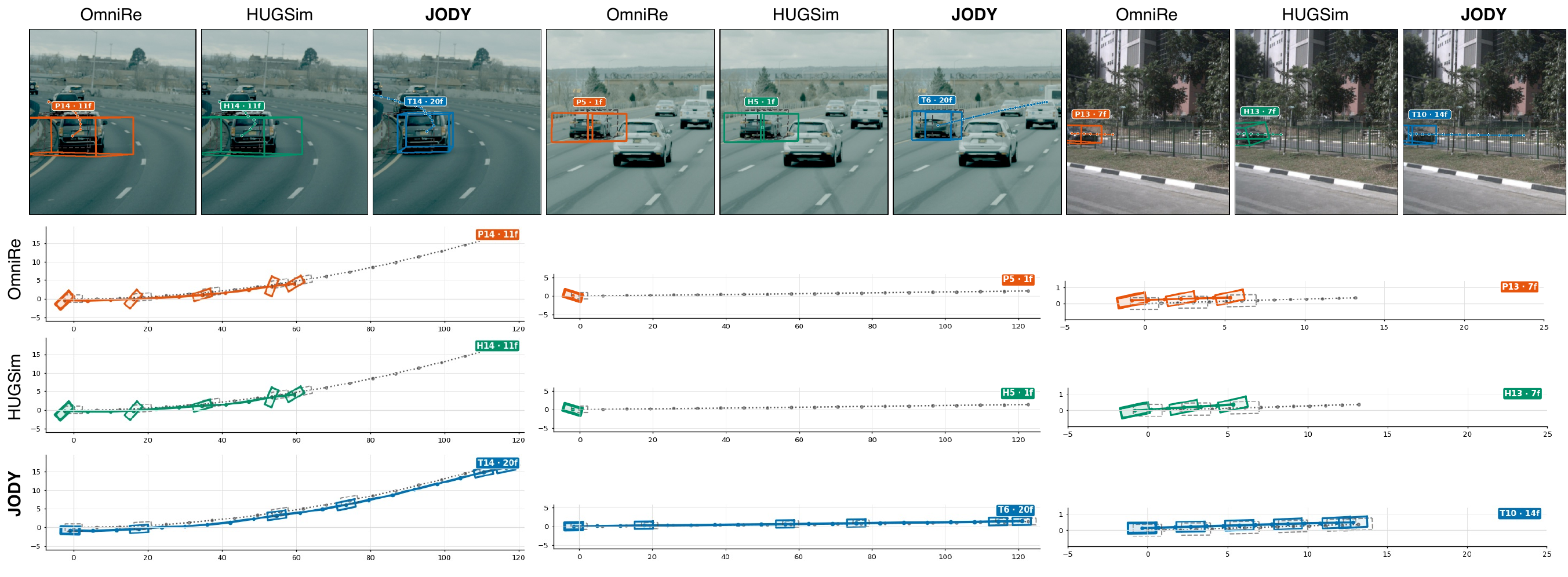}
    \caption{Trajectory and Association Quality. We qualitatively compare the trajectories reconstructed by OmniRe, HUGSim, and JODY. By preserving actor identity across substantially more frames, JODY recovers longer and smoother trajectories, particularly when the input tracklet contains only one or two observations.}
    \label{fig:trajresults}
\end{figure*}

\section{Experiments}
\label{sec:experiments}

We organize our evaluation around three aspects: the need for explicit actor tracks in moving-camera driving reconstruction, robustness to corrupted and automatically generated tracks, and whether JODY’s association can be replicated by motion priors or stronger off-the-shelf trackers.

\paragraph{Data and Supervision.} We evaluate on TruckDrive~\cite{ghilotti2026truckdrive} and nuScenes~\cite{nuscenes2019}, selected for their dense and fast-moving actors, and use SAM3~\cite{carion2025sam3segmentconcepts} as $f_{\mathrm{seg}}$. We consider three regimes: \emph{GT} uses the original tracks; \emph{Corrupted} introduces fragmentation, missing intervals, and pose perturbations; and \emph{Pseudo} uses UniLiPs $3$D boxes~\cite{11533352}. We use the same corruption and views across all methods.

\paragraph{Baselines.} We compare with box-free 4D-GS~\cite{Wu_2024_CVPR} and object-centric HUGSim~\cite{Zhou_2024_CVPR, hugsim}, BezierGS~\cite{Ma2025BezierGS}, and OmniRe~\cite{chen2025omnire}. 

\subsection{Reconstruction under Degraded Tracks}
\label{sec:reconstruction_robustness}

We first examine whether explicit actor tracks can be avoided. As shown in Table~\ref{tab:reconstruction_results}, 4D-GS achieves only $17.41/21.89$ dB dynamic PSNR on TruckDrive/nuScenes, compared with $25.08/24.99$ dB for OmniRe and $29.35/26.74$ dB for JODY using GT tracks. This limitation is evident on TruckDrive, where rapid motions make it difficult for a holistic deformation model to separate foreground and moving actors.

We next evaluate whether reconstruction can tolerate real imperfect tracks. Across both datasets and all track regimes, JODY achieves the highest reconstruction quality. Relative to OmniRe, it improves dynamic PSNR by $4.27/1.75$ dB with GT tracks, $6.56/5.41$ dB under controlled corruption, and $3.10/3.93$ dB with realistic pseudo-tracks on TruckDrive/nuScenes. Notably, with pseudo-tracks, JODY matches OmniRe with GT tracks on TruckDrive in full-image PSNR ($33.78$ versus $33.84$ dB) and SSIM ($0.95$). Its strong performance with GT tracks shows that robustness to annotation errors does not compromise the clean setting. These gains are also qualitatively reflected in Fig.~\ref{fig:method_results}, where JODY produces more complete and coherent actors than OmniRe, HUGSim, and BezierGS. HUGSim and BezierGS regularize continuous motion, but assume that observations assigned to a trajectory already share the correct identity. OmniRe similarly initializes one canonical actor per input track, causing fragmented identities to divide the geometry and appearance of a physical actor across weak representations.

\paragraph{Trajectory Evaluation}
\label{sec:trajectory_experiments}

We isolate trajectory optimization results by initializing OmniRe, HUGSim, and JODY with the same input trajectories and evaluating their output boxes against the GT in Table~\ref{tab:trajectory_results} and Figure~\ref{fig:trajresults}. OmniRe and HUGSim rely on motion priors that are effective when vehicles exhibit smooth motion and stable tracks, but become less suitable under large heading changes, lateral motion, or track fragmentation, where each fragment is optimized independently. By jointly consolidating fragmented observations and optimizing trajectories at the actor level, JODY substantially improves both position and orientation accuracy. Relative to the strongest baseline, HUGSim, JODY reduces translation MAE from $1.93$ m to $0.98$ m on TruckDrive and from $1.64$ m to $0.89$ m on nuScenes, while reducing yaw MAE from $25.71^\circ$ to $8.39^\circ$ and from $22.89^\circ$ to $7.16^\circ$, respectively.

\paragraph{Association-Only Control}
\label{sec:tracker_experiment}

An alternative explanation is that JODY's identity gains could be obtained by changing only the temporal association stage. We therefore include an association-only diagnostic rather than a tracker benchmark: keeping the same UniLiPs $3$D boxes fixed, we replace their original Immortal Tracker~\cite{wang2021immortal} associations with GRAE-3DMOT~\cite{kim2025cvpr-grae3dmot} trained on TruckDrive. Because both variants use identical per-frame boxes, localization errors are held fixed and changes in IDF1 \cite{Ristani2016PerformanceMA} isolate the effect of temporal identity assignment. This association-only replacement raises IDF1  from $27.3$ to $49.5$, an improvement of $22.2$ points. JODY reaches $78.6$ IDF1 from the same initialization, improving by $51.3$ points. Better temporal association is therefore helpful, but it explains only part of the gain; reconstruction-guided actor association also verifies actor observations, repairs fragmented roots, and recovers missing lifecycle states.

\begin{table}[t]
    \centering
    \begin{tabular}{lccc}
    \toprule
    & \multicolumn{3}{c}{
        \textbf{Translation MAE [m] / Yaw MAE [$^\circ$]} $\downarrow$
    } \\
    \cmidrule(lr){2-4}
    \textbf{Dataset}
    & \textbf{OmniRe}
    & \textbf{HUGSim}
    & \textbf{JODY} \\
    \midrule

    TruckDrive
    & 2.11 / 29.19
    & 1.93 / 25.71
    & \textbf{0.98 / 8.39} \\

    nuScenes
    & 1.71 / 25.18
    & 1.64 / 22.89
    & \textbf{0.89 / 7.16} \\

    \bottomrule
\end{tabular}
    \caption{Trajectory optimization results comparing OmniRe, HUGSim and JODY.}
    \label{tab:trajectory_results}
\end{table}

\paragraph{Ablation Experiments}
\label{sec:ablations}

Table~\ref{tab:ablations} traces the contribution of each component from vanilla OmniRe, obtained by disabling all four modules, to the complete JODY model. The $z_{t,c,k}{+}\mathcal G_r$-only variant raises dynamic PSNR from $20.86$ to $22.34$ dB without changing fragmentation or gap recovery, isolating the reconstruction gain due to improved actor initialization before graph repair. Removing persistent video identities $z_{t,c,k}$ from Eq.~\eqref{eq:visual_observations} retains the masks but eliminates video-level association and identity agreement in Eqs.~\eqref{eq:tracklet_linking} and~\eqref{eq:actor_matching}, reducing dynamic PSNR by $1.94$ dB and preventing missing-state recovery. Disabling the track-to-root map $\rho$ in Eq.~\eqref{eq:tracklet_linking} prevents fragment consolidation, resulting in a $1.75$ dB drop and likewise zero recovered states. Removing the mask-LiDAR initialization of the canonical assets $\mathcal G_r$ used in Eq.~\eqref{eq:root_rendering} preserves the repaired graph but lowers dynamic PSNR to $23.51$ dB and gap recall to $0.333$. Finally, disabling lifecycle activation $\ell_{r,t}$ from Eq.~\eqref{eq:verified_lifecycle} leaves identity fragmentation unchanged but reduces gap recall to zero. Together, these components yield the highest dynamic PSNR, reduce the number of reconstructed fragments per GT actor from $5.12$ to $1.69$, and achieve the best precision and recall on GT-visible states missing from the pseudo-tracks. Additionally, we compare results against OmniRe using the same repaired actor graph, identical SAM3 observations, and Gaussian initialization. On TruckDrive (pseudo), JODY improves full/dynamic PSNR by +2.65/+4.95 dB over the frozen repaired-graph control. Even when native pose optimization is enabled for the control, JODY retains gains of +1.61/+2.98 dB, respectively, isolating the contribution of reconstruction-guided optimization beyond graph preprocessing and conventional pose fitting.

\begin{table}[t]
    \centering

    \setlength{\tabcolsep}{3.5pt}
    \small
    \begin{tabular}{@{}cccccccc@{}}
    \toprule
    \shortstack{\textbf{ID}\\$z_{t,c,k}$}
    & \shortstack{\textbf{Root}\\$\rho$}
    & \shortstack{\textbf{Actor}\\$\mathcal{G}_{r}$}
    & \shortstack{\textbf{Gap}\\$\ell_{r,t}$}
    & \shortstack{\textbf{Dyn.}\\\textbf{PSNR} $\uparrow$}
    & \shortstack{\textbf{Frag.}\\\textbf{/ GT} $\downarrow$}
    & \shortstack{\textbf{Gap}\\\textbf{Prec.} $\uparrow$}
    & \shortstack{\textbf{Gap}\\\textbf{Recall} $\uparrow$} \\
    \midrule

    \xmark & \xmark & \xmark & \xmark
    & 20.86 & 5.12 & 0.000 & 0.000 \\

    \xmark & \cmark & \cmark & \cmark
    & 22.02 & 5.12 & 0.000 & 0.000 \\

    \cmark & \xmark & \cmark & \cmark
    & 22.21 & 5.12 & 0.000 & 0.000 \\

    \cmark & \xmark & \cmark & \xmark
    & 22.34 & 5.12 & 0.000 & 0.000 \\

    \cmark & \cmark & \xmark & \cmark
    & 23.51 & \textbf{1.69}
    & 0.857 & 0.333 \\

    \cmark & \cmark & \cmark & \xmark
    & 23.37 & \textbf{1.69}
    & 0.000 & 0.000 \\

    \cmark & \cmark & \cmark & \cmark
    & \textbf{23.96}
    & \textbf{1.69}
    & \textbf{0.892}
    & \textbf{0.426} \\

    \bottomrule
\end{tabular}
    \caption{Component ablation on real pseudo-tracks following the method notation: $z_{t,c,k}$, $\rho$, $\mathcal{G}_{r}$, and $\ell_{r,t}$.}
    \label{tab:ablations}
\end{table}

\section{Conclusions}
We introduce JODY, a reconstruction-guided method that turns imperfect actor tracks into reliable structure for dynamic Gaussian scene reconstruction. Across noisy human annotations, controlled corruptions, and realistic pseudo-labels, JODY improves reconstruction by over $4$\,dB PSNR on dynamic objects, increases identity consistency by $51.3$ IDF1 points, recovers missing actor states, nearly halves translation error, and reduces yaw error by two thirds. These results show that scalable object-centric reconstruction can move beyond perfect annotations by optimizing identity, geometry, visibility, and appearance throughout the reconstruction.

\section*{Acknowledgements}
Felix Heide was supported by an NSF CAREER Award (2047359), a Packard Foundation Fellowship, a Sloan Research Fellowship, a Sony Young Faculty Award, a Project X Innovation Award, a Amazon Science Research Award, and a Bosch Research Award. Felix Heide is a co-founder of Algolux (now Torc Robotics), Head of AI at Torc Robotics, and a co-founder of Cephia AI.

\bibliography{aaai2027}


\end{document}